\documentclass{article}
\usepackage{iclr2027_conference,times}

\usepackage{graphicx}
\usepackage{amsmath}
\usepackage{amssymb}
\usepackage{booktabs}
\usepackage{multirow}
\usepackage{xcolor}
\usepackage[utf8]{inputenc}
\usepackage[T1]{fontenc}

\newif\ifmarkup
\markupfalse                      

\ifmarkup
  \newcommand{\red}[1]{{\color{red}#1}}
  \definecolor{revpurple}{rgb}{0.50,0.00,0.60}
  \newcommand{\pur}[1]{{\color{revpurple}#1}}
  
\else
  \newcommand{\red}[1]{#1}
  \newcommand{\pur}[1]{#1}
\fi
\newcommand{\removed}[1]{}

\makeatletter
\DeclareRobustCommand\onedot{\futurelet\@let@token\@onedot}
\def\@onedot{\ifx\@let@token.\else.\null\fi\xspace}
\makeatother
\usepackage{xspace}
  
\def\ie{\emph{i.e}\onedot}

\def\bx{\mathbf{x}}
\def\bt{\mathbf{t}}
\def\bz{\mathbf{z}}
\def\bc{\mathbf{c}}

\def\bmu{\boldsymbol{\mu}}

\usepackage[normalem]{ulem}


\usepackage{hyperref}
\usepackage{url}

\title{Learning Paired Image--Text Modes for\\Multimodal Dataset Distillation}

\author{
\textbf{Sahar Rahimi Malakshan$^{1}$, Mohammad Saeed Ebrahimi Saadabadi$^{1}$, Ali Dabouei$^{2}$}\\
\textbf{Nasser Nasrabadi$^{3}$, Jeremy M. Dawson$^{1}$} \\
$^{1}$Lane Department of Computer Science and Electrical Engineering, West Virginia University \\
$^{2}$Neptune Technologies \\
$^{3}$Oakland University \\
\texttt{sr00033@mix.wvu.edu}
}

\iclrfinalcopy
\begin{document}

\maketitle

\begin{abstract}
Multimodal dataset distillation (MDD) compresses a large image--text corpus into a small
synthetic set on which a vision--language model can be trained. Generative MDD methods
cluster each modality separately and then pair image and text clusters by a post-hoc
assignment; nothing in two independent clusterings forces cluster $k$ to denote the same
concept in both modalities, and the non-differentiable matching cannot correct this. We
present CM$^2$ (Cross-Modal Mode learning), which makes cross-modal correspondence part of mode discovery rather than a
step after it. CM$^2$ learns $K$ image and $K$ text modes, one pair per slot of the
distillation budget, in a frozen vision--language embedding space. Its core is cross-modal
swapped prediction: the image of a pair must predict the mode assignment of its caption and
vice versa, with assignments balanced over the $K$ slots, so that index $k$ comes to denote
one concept in both modalities. A mode-level contrastive term aligns same-index modes and
keeps the two banks distinct, and a mode-anchoring term ties each mode to the raw-scale
centroid of the samples it owns, so the learned modes are decoded directly and are
themselves the distilled set. CM$^2$ requires no offline clustering, no post-hoc matching
and no generator fine-tuning. It raises cross-modal index agreement by $30$--$85\%$ over
post-hoc matching and reduces mismatched image--caption pairs from $7.2\%$ to $0.1\%$ on
Flickr30K at the largest budget. Across two benchmarks, four budgets and two evaluation
backbones unseen during distillation, it improves mean retrieval recall over the strongest
generative MDD baseline in all $16$ settings, by $+2.60$ on Flickr30K and
$+1.61$ on MS-COCO on average. Code is available at \url{https://github.com/SaharR1372/CM2}.
\end{abstract}

\section{Introduction}
\label{sec:intro}

Vision--language models such as CLIP~\citep{radford2021learning} and
ALIGN~\citep{jia2021scaling} learn transferable multimodal representations from image--text
corpora whose scale buys semantic coverage at a high cost in storage, curation and
training~\citep{sharma2018conceptual,lin2014microsoft,schuhmann2022laion,zhai2023sigmoid},
which raises the question of whether a competitive model can be trained on far fewer
pairs~\citep{wu2024vision,xu2024low}. Selecting a subset by coreset methods, herding or
filtering~\citep{farahani2009facility,welling2009herding,gadre2023datacomp} covers the
semantic diversity of the source poorly and is itself expensive at corpus
scale~\citep{zhao2025edge,choi2026multimodal}.

\begin{figure}[t]
  \centering
  \includegraphics[width=0.72\linewidth]{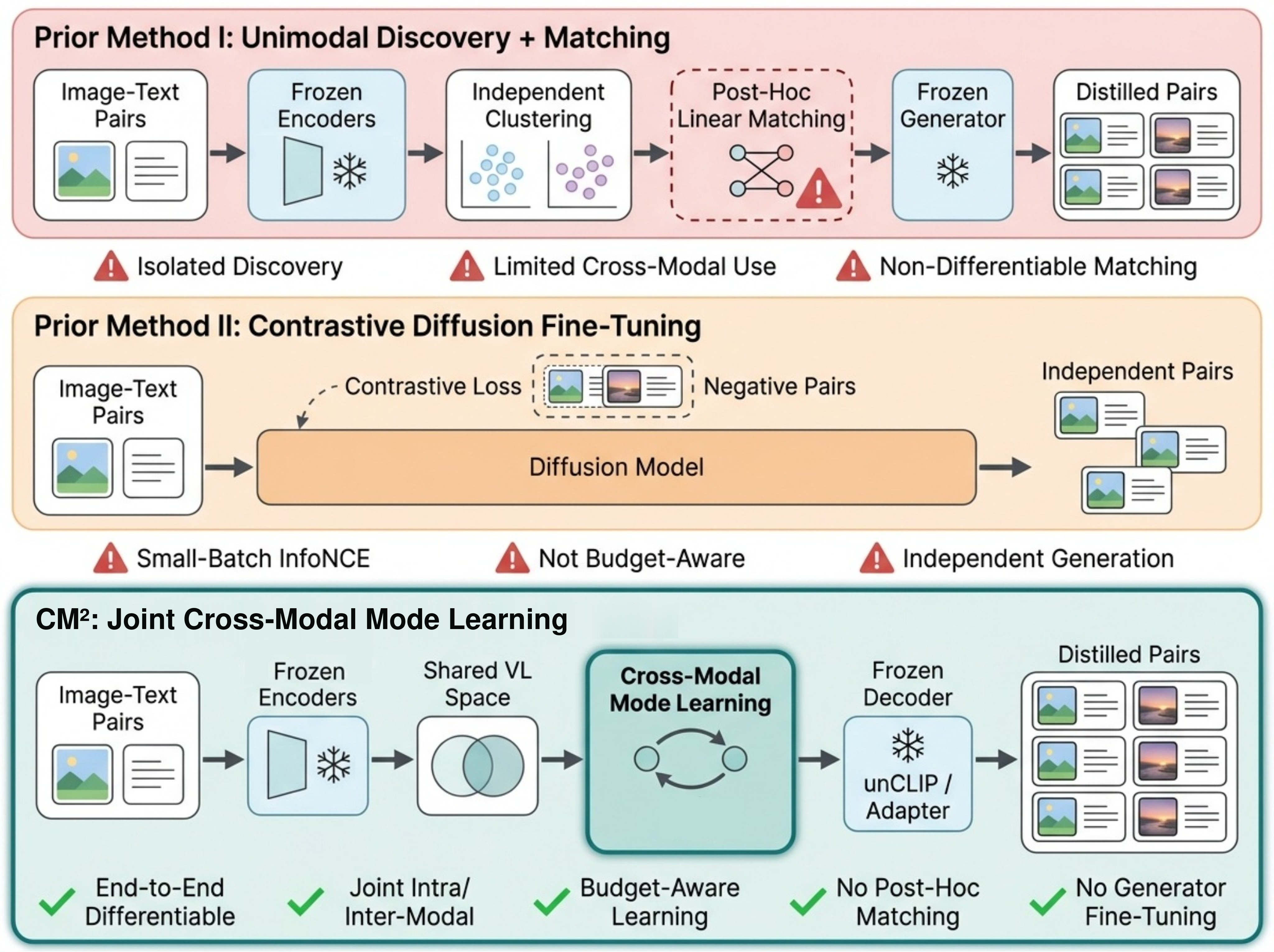}
    \caption{CM$^2$ compared with existing generative multimodal
dataset-distillation paradigms.
\emph{Top:} Prototype-based approaches discover image and text modes
independently and subsequently align them through a non-differentiable
post-hoc matching step, limiting cross-modal interaction during mode
discovery. \emph{Middle:} Contrastive diffusion fine-tuning relies on
in-batch negative pairs, is not explicitly tied to the distillation budget,
and generates distilled pairs independently. \emph{Bottom:} CM$^2$ instead
learns $K$ budget-indexed image--text modes jointly in a frozen
vision--language embedding space, directly establishing cross-modal
correspondence without post-hoc matching or generator fine-tuning. A frozen
decoder or lightweight adapter then synthesizes one distilled pair from each
learned mode.}
   \label{fig:intro1}
\vspace{-10pt}
\end{figure}

Dataset distillation (DD)~\citep{wang2018dataset} instead synthesizes a small set that
retains the training value of the original~\citep{zhao2021datasetgrad,cazenavette2022dataset,zhao2023dataset},
but its conventional form is bi-level and reintroduces the computational cost it sets out to
remove~\citep{lee2026covmatch,zhang2026beyond,wu2024vision,xu2024low}. Generative DD (GDD)
avoids the inner loop by conditioning a diffusion
prior~\citep{li2025generative,zhou2025coda,chan2025mgd,zhao2025edge,choi2026multimodal}:
dense regions of the data distribution, \ie\ modes, are obtained by $k$-means or a GMM and
then used to guide generation~\citep{chan2025mgd,su2024d}. Multimodal DD (MDD) extends
distillation to the image--text contrastive setting~\citep{wu2024vision}, where the
single-modality design of these clustering procedures becomes the difficulty.

\citet{choi2026multimodal} bring inter-modality information into GDD through a post-hoc
linear assignment~\citep{kuhn1955hungarian}, but the clustering itself remains within one
modality, so inter-modality relations stay underexplored~\citep{zhao2025edge}, and the
discrete matching stage is non-differentiable~\citep{burkard1999linear};
Fig.~\ref{fig:intro1} (top). \citet{zhao2025edge} instead fold contrastive training into
diffusion fine-tuning~\citep{radford2021learning,oord2018representation}, which aligns the
modalities but drops the distillation budget from training and inference alike: the
generator is never asked to cover the target distribution with a given number of pairs, and
the result is a set of independently drawn samples rather than a compact one;
Fig.~\ref{fig:intro1} (middle). Folding InfoNCE into generator fine-tuning is also awkward
in practice, since generative training caps the batch size while contrastive learning needs
many in-batch negatives.\footnote{\citet{zhao2025edge} fine-tune with a batch size of $8$,
very small for InfoNCE~\citep{he2020momentum,wu2018unsupervised}.}

In this paper we propose Cross-Modal Mode learning (CM$^2$), a generative MDD framework that learns image and text
modes jointly and differentiably under an explicit distillation budget, with no offline mode
extraction, no post-hoc matching and no generative-model fine-tuning. Working in the shared
embedding space of a frozen vision--language model~\citep{radford2021learning,jia2021scaling},
CM$^2$ casts MDD as a self-supervised problem: given a pair, the two modalities are treated
as complementary realizations of one concept, and the mode assignment of each is predicted
from the representation of the other. Modes are therefore discovered by prediction
consistency rather than by an offline clustering procedure, and both intra- and
inter-modality structure enter the discovery step.

Because the assignment is differentiable, a mode-level contrastive term can be added to it,
matching each mode with its counterpart in the other modality while keeping the two banks
from collapsing onto one another. A second term anchors each mode to the region its assigned
samples occupy, which removes the last non-differentiable stage: the learned modes are the
distilled samples, handed directly to the generator.

Our contributions are summarized as follows:

\begin{itemize}
\item We propose CM$^2$, a budget-aware generative MDD framework that learns $K$ image and
$K$ text modes jointly and differentiably in a frozen vision--language embedding space,
without offline clustering or generator fine-tuning. Each same-index pair becomes one
distilled image--text pair, so $K$ is both the optimization budget and the size of the
distilled set.

\item We introduce cross-modal swapped mode learning with an equipartition constraint and a
mode-level contrastive objective, which establishes the correspondence between the two banks
during optimization instead of recovering it afterwards, while keeping the budget slots
evenly used and the two banks distinct.

\item We introduce mode anchoring, a scale-free term that regresses each mode onto the
raw-scale soft centroid of the samples the transport plan assigns to it. Its target is read
off the real data rather than set by hand, so one weight transfers across datasets and
budgets. It removes the last non-differentiable step of the pipeline and makes the learned
modes the distilled samples.

\item Across two benchmarks, four budgets and two evaluation backbones unseen during
distillation, CM$^2$ improves mean recall over the strongest generative MDD baseline in all
$16$ evaluated settings, by $+2.60$ on Flickr30K and $+1.61$ on MS-COCO on
average, and raises cross-modal index agreement in every setting. The advantage
persists when the encoder and the generator are replaced.

\end{itemize}

\section{Related Work}
\subsection{Conventional Dataset Distillation}
Dataset distillation (DD) compresses a training set $\mathcal{D}$ into a small synthetic set
$\mathcal{S}$ on which a model trains to comparable accuracy~\citep{wang2018dataset}. Early
formulations are bi-level, optimizing $\mathcal{S}$ through the training dynamics of a model
fitted to it~\citep{lee2022dataset,zhao2021dataset,du2024sequential,kim2022dataset};
differentiating through that inner loop is the cost subsequent work removes, by matching
gradients~\citep{zhao2021datasetgrad,zhao2021dataset}, features or
distributions~\citep{wang2022cafe,zhao2023dataset,liu2023dream,zhang2024m3d}, or training
trajectories~\citep{cazenavette2022dataset,du2023minimizing,cui2023scaling}, and more
recently through decoupled optimization, compact parameterizations, frequency-domain
representations and neural
fields~\citep{yin2023squeeze,shao2024generalized,sun2024diversity,tran2025enhancing,shao2024elucidating,liu2022dataset,deng2022remember,wei2023sparse,shin2023frequency,shin2025distilling,zhang2023accelerating,feng2023embarrassingly}.
These methods stay tied to the architecture, optimizer and budget they were tuned for.

\subsection{Generative Dataset Distillation}
Generative DD (GDD) replaces pixel optimization with a pretrained generative prior. One line
optimizes latent codes of GANs~\citep{zhao2022synthesizing,zhang2023dataset},
StyleGAN~\citep{cazenavette2023generalizing,zhong2025hierarchical} or latent diffusion
models~\citep{moser2024latent,wang2025cao}; a second distills the corpus into the parameters
or the sampling behavior of the generator~\citep{wang2024dim,gu2024efficient,su2024d}; a
third estimates dense regions of the data distribution, \ie\ modes, and conditions
generation on them~\citep{su2024d,chan2025mgd,zhao2025taming}. In MGD$^3$, representative of the third, class-wise modes are found by $k$-means or a GMM
and sampling is steered toward distinct modes, raising intra-class diversity at no training
cost~\citep{chan2025mgd}. All three lines target unimodal classification, and the third
discovers its modes offline, within one modality, by a non-differentiable procedure.

\subsection{Multi-modal Dataset Distillation}
\label{sec:mdd}
Multimodal DD (MDD) targets the joint image--text distribution rather than a
class-conditional image distribution, so the distilled set must preserve alignment as well
as diversity~\citep{wu2024vision,xu2024low,radford2021learning}. Optimization-based methods
carry the conventional machinery over: MTT-VL~\citep{wu2024vision} optimizes synthetic
images and text features by trajectory matching, TESLA-VL~\citep{cui2023scaling} bounds the
memory this requires, LoRS~\citep{xu2024low} distills a low-rank image--text similarity
matrix in place of a one-to-one correspondence, and later work addresses modality collapse
and robustness~\citep{zhang2026beyond,dang2025multi}. All inherit the cost and the
architecture dependence of the methods they extend~\citep{zhong2023towards}.

Generative MDD methods differ chiefly in \emph{where} cross-modal correspondence is
established. EDGE~\citep{zhao2025edge} imposes it on the generator, fine-tuning a diffusion
model with an auxiliary contrastive objective; the distilled pairs are then drawn
independently, so the budget enters only as the number of samples requested. Prototype-guided
data synthesis (PDS)~\citep{choi2026multimodal} keeps the generator frozen and recovers
correspondence after the fact, clustering CLIP image and text embeddings separately and
matching the two prototype sets by linear
assignment~\citep{sculley2010web,kuhn1955hungarian} before decoding with
unCLIP~\citep{ramesh2022hierarchical}; the budget fixes the number of clusters, but mode
discovery in each modality proceeds blind to the other. \citet{jeong2026multimodal}
initialize synthetic pairs from clusters of the \emph{joint} embedding space and update them
against interpolated teachers, so the modes themselves are never optimized. These methods
are not all evaluated on one scale: EDGE and \citet{jeong2026multimodal} fine-tune the
evaluation backbone and take sentence features from a frozen BERT, whereas
\citet{choi2026multimodal}, whose protocol we adopt, keeps the backbone frozen and uses the
CLIP text encoder. We therefore compare only against methods evaluated under a single
protocol.

CM$^2$ departs from all three: correspondence is neither imposed on the generator nor
recovered post hoc but is a property of the optimization, both banks being learned jointly
under a shared index and an equipartition constraint defined over the budget. We share with
\citet{jeong2026multimodal} the premise that the joint space carries structure per-modality
clustering discards, but they use it only to initialize pairs that are then matched against
a teacher. The swapped-prediction objective itself comes from self-supervised representation
learning~\citep{caron2020unsupervised}, where the prototypes are auxiliary to training an
encoder: their number is a free hyperparameter and they are discarded afterwards. In
CM$^2$ the roles are reversed: the encoders are frozen, the two mode banks are the only
learned parameters, their number is the distillation budget $K$, and each same-index pair
of modes is released as one distilled image--text pair.
\vspace{-10pt}

\section{Method}
\label{sec:method}
\pur{
\begin{figure}[t]
\centering
\includegraphics[width=0.99\linewidth]{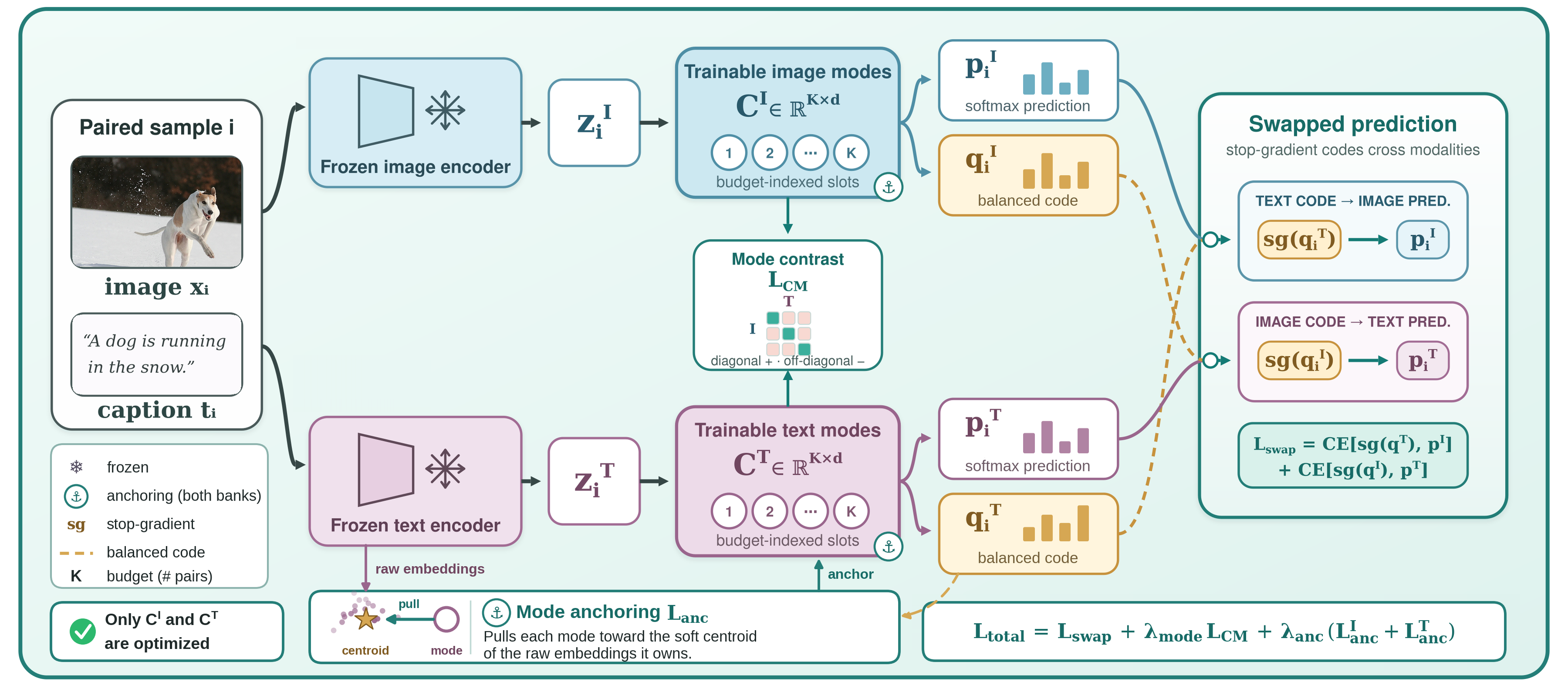}
\caption{Overview of CM$^2$.
Frozen encoders map a paired image and caption into a shared embedding space. In each
modality, similarities to $K$ trainable, budget-indexed modes give a softmax prediction
$p_i^m$ and a balanced code $q_i^m$ satisfying the equipartition constraint of
Eq.~\eqref{eq:polytope}. The stop-gradient codes are swapped across modalities, so the text
code supervises the image prediction and the image code the text prediction
(Eq.~\eqref{eq:swap}), while $\mathcal{L}_{\mathrm{CM}}$ aligns same-index modes and
separates the rest. Mode anchoring (Eq.~\eqref{eq:anchor}) pulls each mode toward the soft
centroid of the raw embeddings it owns; it acts on both banks and is drawn for the text
branch. Only $C^I$ and $C^T$ are optimized.}
\label{fig:method}
\end{figure}
\vspace{-1.6em} 
}

\begin{table}[t]
\centering
\caption{Mean retrieval recall across multimodal dataset-distillation methods.
Each entry is the mean of IR@$\{1,5,10\}$ and TR@$\{1,5,10\}$ on the real test split for a
distilled set of $K$ pairs, evaluated with a frozen backbone unseen during distillation
under the cross-architecture protocol of~\citet{choi2026multimodal}: the image backbone is
frozen and the text encoder is the frozen CLIP text encoder with a learnable projection
head. Best per column in \textbf{bold}. $^{\dagger}$Reported
by~\citet{choi2026multimodal} under this protocol; these scores differ from the
same-architecture scores reported for TESLA-VL and LoRS elsewhere. PDS is the published
number at $K\!\in\!\{100,300\}$ and our
reproduction at $K\!=\!500$; ``--'' marks a setting the source does not report.\vspace{2pt}}
\label{tab:broad}
\resizebox{0.92\linewidth}{!}{%
\begin{tabular}{l ccc ccc ccc ccc}
\toprule
& \multicolumn{6}{c}{\textbf{Flickr30K}} & \multicolumn{6}{c}{\textbf{MS-COCO}} \\
\cmidrule(lr){2-7}\cmidrule(lr){8-13}
& \multicolumn{3}{c}{NF-ResNet50} & \multicolumn{3}{c}{ViT-T/16} & \multicolumn{3}{c}{NF-ResNet50} & \multicolumn{3}{c}{ViT-T/16} \\
\cmidrule(lr){2-4}\cmidrule(lr){5-7}\cmidrule(lr){8-10}\cmidrule(lr){11-13}
Method & $100$ & $300$ & $500$ & $100$ & $300$ & $500$ & $100$ & $300$ & $500$ & $100$ & $300$ & $500$ \\
\midrule
\multicolumn{13}{l}{\emph{Frozen CLIP text encoder (protocol of~\citet{choi2026multimodal})}} \\
TESLA-VL$^{\dagger}$~\citep{cui2023scaling} & 15.55 & 29.93 & -- & 8.00 & 16.20 & -- & 6.60 & 13.27 & -- & 1.55 & 6.68 & -- \\
LoRS$^{\dagger}$~\citep{xu2024low} & 20.13 & 26.32 & -- & 11.35 & 14.48 & -- & 7.12 & 9.00 & -- & 2.73 & 4.05 & -- \\
PDS~\citep{choi2026multimodal} & 24.73 & 37.57 & 40.91 & 17.58 & 24.68 & 28.00 & 11.67 & 18.00& 19.75 & 8.08 & 12.47 & 13.79 \\
\textbf{CM$^2$ (ours)} & \textbf{29.97} & \textbf{40.14} & \textbf{44.61} & \textbf{19.07} & \textbf{26.54} & \textbf{29.41} & \textbf{12.67} & \textbf{20.00} & \textbf{22.80} & \textbf{9.46} & \textbf{13.48} & \textbf{14.88} \\
\addlinespace[1pt]
\midrule
Full dataset$^{\dagger}$ & \multicolumn{3}{c}{61.02} & \multicolumn{3}{c}{51.05} & \multicolumn{3}{c}{39.72} & \multicolumn{3}{c}{33.37} \\
\bottomrule
\end{tabular}}
\vspace{-10pt}
\end{table}

\subsection{Notation and Problem Formulation}
\label{sec:formulation}

Let $\mathcal{D}=\{(\bx_i,\bt_i)\}_{i=1}^{N}$ be an image--text corpus. MDD seeks a compact
synthetic set $\mathcal{S}=\{(\tilde{\bx}_k,\tilde{\bt}_k)\}_{k=1}^{K}$, $K\ll N$, on which
a vision--language model trains to the behavior it would acquire from $\mathcal{D}$:
\begin{equation}\label{maindd}
\resizebox{0.92\linewidth}{!}{$
\begin{aligned}
\mathcal{S}^{*} =
\arg\min_{\mathcal{S}}
\mathbb{E}_{\mathcal{B}\sim \mathcal{D}}
\left[
\left|
{\mathcal{L}}_{\mathrm{ITC}}(\mathcal{B};\theta_{\mathcal{S}})
-{\mathcal{L}}_{\mathrm{ITC}}(\mathcal{B};\theta_{\mathcal{D}})
\right|
\right],
\qquad
\theta_{\mathcal{S}}=
\arg\min_{\theta}
{\mathcal{L}}_{\mathrm{ITC}}(\mathcal{S};\theta),
\end{aligned}$}
\end{equation}
where $\mathcal{B}$ is a batch of pairs and $\mathcal{L}_{\mathrm{ITC}}$ is the
bidirectional InfoNCE objective of~\citet{radford2021learning} at temperature $\tau$,
computed on the unit-normalized embeddings $\bz_i^m=\mathbf{e}_i^m/\|\mathbf{e}_i^m\|_2$,
$m\in\{I,T\}$, of the raw encoder outputs $\mathbf{e}_i^I=f_{\phi}^{I}(\bx_i)$ and
$\mathbf{e}_i^T=f_{\phi}^{T}(\bt_i)$.

Solving Eq.~\eqref{maindd} directly requires optimizing synthetic pairs through the
training dynamics of a vision--language model. We instead distill in the embedding space of
a frozen pretrained model, and learn $K$ paired modes
$\{(\bc_1^I,\bc_1^T),\dots,(\bc_K^I,\bc_K^T)\}$, each pair a distilled image--text semantic
unit, which a frozen generative model later renders into a viewable pair.

The modes are trainable parameters. This is what separates CM$^2$ from the clustering-based
pipelines it replaces~\citep{choi2026multimodal,li2025generative,chan2025mgd,zhou2025coda},
which alternate between assigning single-modality features to clusters and recomputing each
cluster from the features assigned to it, one modality at a time, and only afterwards pair
the two mode sets. Following contrastive instance learning~\citep{wu2018unsupervised}, we
treat the image and the caption of a pair as two realizations of one concept and require the
cluster assignment, or \emph{code}, predicted from one modality to agree with the code of
the other. Mode discovery becomes differentiable, which in turn admits an inter-modality
contrastive term that aligns same-index modes and keeps the two banks from collapsing onto
each other.

We use CLIP~\citep{radford2021learning} as the frozen encoder pair and, following
\citet{choi2026multimodal}, an unCLIP decoder, since off-the-shelf Stable Diffusion was not
trained to consume a CLIP image embedding; Sec.~\ref{sec:transfer} shows an adapter-based
alternative~\citep{ye2023ip} serves as well.

\subsection{Cross-Modal Mode Learning}

Mode-based generative MDD discovers image modes without knowing how the captions are
organized, and text modes without knowing which images they co-occur with. CM$^2$ removes
that separation by requiring each modality to predict the other's mode assignment
(Fig.~\ref{fig:method}).

We parameterize the $K$ image and $K$ text modes as two learnable matrices
$C^I=[\bc_1^I,\ldots,\bc_K^I]^\top\in\mathbb{R}^{K\times d}$ and
$C^T=[\bc_1^T,\ldots,\bc_K^T]^\top\in\mathbb{R}^{K\times d}$,
with rows $\bc_k^I,\bc_k^T\in\mathbb{R}^d$. The terms of this section and the next act on
the row-normalized banks, and we write $\bc_k^m$ for $\bc_k^m/\|\bc_k^m\|_2$ wherever a mode
enters a similarity; the rows themselves are left free to carry the scale set in
Sec.~\ref{sec:anchor}. For an image feature $\bz_i^I$ and a text feature $\bz_i^T$, the soft
mode predictions are
\begin{equation}\label{eq:assign}
p_i^I = \mathrm{softmax}\left(\frac{C^I \bz_i^I}{\tau_p}\right),
\qquad
p_i^T = \mathrm{softmax}\left(\frac{C^T \bz_i^T}{\tau_p}\right),
\end{equation}
where $\tau_p$ controls assignment sharpness. To rule out the degenerate solution in which
all samples collapse onto a few modes, the balanced codes $q_i^I$ and $q_i^T$ are computed
under an equipartition constraint, following online swapped-assignment
learning~\citep{caron2020unsupervised}.
{Concretely, for modality $m\in\{I,T\}$, let $\mathrm{Sim}^m\in\mathbb{R}^{K\times |\mathcal{B}|}$ collect the mode--sample similarity scores {of all $|\mathcal{B}|$ samples}, $[\mathrm{Sim}^m]_{k,i}=(\bc_k^m)^\top \bz_i^m$. The assignment matrix $Q^m$ is then obtained by solving an entropy-regularized optimal-transport problem,}
\begin{equation}\label{eq:sinkhorn}
Q^m = \arg\max_{Q\in\mathcal{Q}}\ \mathrm{Tr}\!\left(Q^{\top}\mathrm{Sim}^m\right) + \epsilon\, H(Q),
\end{equation}
{where $H(Q)=-\sum_{k,i}Q_{ki}\log Q_{ki}$ is the entropy, $\epsilon$ controls its strength, and}
\begin{equation}\label{eq:polytope}
\mathcal{Q}=\left\{Q\in\mathbb{R}_{+}^{K\times |\mathcal{B}|}\ :\ Q\mathbf{1}_{|\mathcal{B}|}=\tfrac{1}{K}\mathbf{1}_{K},\quad Q^{\top}\mathbf{1}_{K}=\tfrac{1}{|\mathcal{B}|}\mathbf{1}_{|\mathcal{B}|}\right\}
\end{equation}
{is the transportation polytope whose marginals split the samples equally over the $K$
modes, so no mode is unused and none absorbs the batch. Eq.~\eqref{eq:sinkhorn} is solved by
a few Sinkhorn--Knopp iterations~\citep{caron2020unsupervised}, and $q_i^m$ is the $i$-th
column of $Q^m$ rescaled to sum to one.} 

Treating $\bz_i^I$ and $\bz_i^T$ as complementary realizations of one instance, we require
each to predict the other's assignment, giving the cross-modal swapped loss
\begin{equation}\label{eq:swap}
\mathcal{L}_{\mathrm{swap}}
=
-\frac{1}{|\mathcal{B}|}
\sum_{i=1}^{|\mathcal{B}|}
\left[
(q_i^T)^\top \log p_i^I
+
(q_i^I)^\top \log p_i^T
\right].
\end{equation}
Assignments are formed online and are shaped by cross-modal consistency, so each modality
contributes to how the other partitions the corpus.

\subsection{Cross-Modality Contrastive Alignment}
Since the two banks are learned jointly, same-index modes are two views of one concept, and
contrast can be applied at the level of the modes themselves: for image mode $\bc_k^I$ the
positive is $\bc_k^T$ and the negatives are $\{\bc_l^T\}_{l\neq k}$, and symmetrically for
each text mode. With mode-level temperature $\tau_m$ and cross-modal similarity
$s_{kl}=(\bc_k^I)^\top\bc_l^T/\tau_m$ between the $k$-th image mode and the $l$-th text mode,
the bidirectional mode-level contrastive loss is
\begin{equation}
\begin{aligned}
\mathcal{L}_{\mathrm{CM}}
=
-\frac{1}{2K}
\sum_{k=1}^{K}
\left[
\log
\frac{\exp(s_{kk})}
{\sum_{l=1}^{K}\exp(s_{kl})}
+
\log
\frac{\exp(s_{kk})}
{\sum_{l=1}^{K}\exp(s_{lk})}
\right].
\end{aligned}
\label{eq:mode_contrastive}
\end{equation}
The two terms align each mode with its counterpart in either direction. The negatives do
work the equipartition constraint cannot: Eq.~\eqref{eq:polytope} keeps the samples spread
over the $K$ slots, whereas the negatives keep $C^I$ and $C^T$ from converging on a single
shared matrix and losing the modality-specific structure the distilled set is meant to
carry.

\subsection{Mode Anchoring}
\label{sec:anchor}

Both terms so far are defined on row-normalized views of the banks --- a softmax over
cosine similarities, and inner products between unit directions --- so neither constrains
the radial coordinate of a mode, nor any component shared by every embedding in the corpus,
which is common to all logits and cancels in the softmax. The objective fixes the direction
of each mode and leaves its position within the encoder's output distribution undetermined.
This does not matter for clustering, but it matters at synthesis time: the
decoder is a conditional model estimated on that distribution, and its behavior is specified
only where the estimate is supported.

Prior generative pipelines resolve this with a non-parametric pass after optimization
that replaces each mode by the mean of the samples assigned to it
(Appendix~\ref{app:posthoc}). We instead constrain the modes
during optimization, so that the quantity being optimized is also the quantity being
decoded. Let $Q^m$ be the transport plan of Eq.~\eqref{eq:sinkhorn}, held fixed. The plan assigns a
distribution of mass over samples to each slot, whose weighted first moment
\begin{equation}\label{eq:centroid}
\bmu_k^m
=
\frac{\sum_{i} Q_{ki}^m\,\mathbf{e}_i^m}{\sum_{i} Q_{ki}^m}
\end{equation}
is the location in the encoder's raw output space that slot $k$ currently summarizes. We
regularize each mode toward that location,
\begin{equation}\label{eq:anchor}
\mathcal{L}_{\mathrm{anc}}^{m}
=
\frac{1}{K}\sum_{k=1}^{K}
\frac{\bigl\|\bc_k^m-\mathrm{sg}[\bmu_k^m]\bigr\|_2^2}
     {\bigl\|\mathrm{sg}[\bmu_k^m]\bigr\|_2^2},
\end{equation}
where $\mathrm{sg}[\cdot]$ is the stop-gradient operator, so the term acts on the modes
alone and does not propagate into the assignment. Two properties are deliberate. The target
is a statistic of the real corpus rather than a quantity introduced by hand, so the
constraint carries no free parameter beyond its weight; and normalizing the residual by the
magnitude of that target makes the term invariant to the scale of the embedding space, so
one weight applies across modalities, datasets and budgets. We fix
$\lambda_{\mathrm{anc}}=1$ throughout and never select it against retrieval.

\subsection{Overall Objective and Distilled Dataset}
\label{sec:objective}
The complete objective is
\begin{equation}\label{eq:total}
\mathcal{L}_{\mathrm{total}}
=
\mathcal{L}_{\mathrm{swap}}
+
\lambda_{\mathrm{mode}}\mathcal{L}_{\mathrm{CM}}
{}+\lambda_{\mathrm{anc}}\bigl(\mathcal{L}_{\mathrm{anc}}^{I}+\mathcal{L}_{\mathrm{anc}}^{T}\bigr),
\end{equation}
and is minimized over $C^I$ and $C^T$ alone; the encoders stay frozen, so the procedure
never differentiates through them and is independent of the downstream architecture.

Under Eq.~\eqref{eq:total} each bank is fixed in direction by the cross-modal terms and
in position by Eq.~\eqref{eq:anchor}, so it is a valid decoder condition when training
ends. The distilled dataset is therefore $(C^I,C^T)$ itself: the optimized parameters are
the compressed corpus, and nothing is estimated between optimization and use. The frozen
decoder that renders $\bc_k^I$ is a fixed readout, not a stage of the method. We retain the
agreement cells $\Omega_k$ of Appendix~\ref{app:posthoc} only as a diagnostic of index
agreement, and the post-hoc means only as the construction anchoring is compared against.

\paragraph{Synthesis.} Each text mode $\bc_k^T$ is mapped to its nearest caption in the
training corpus, and the image mode $\bc_k^I$ is decoded by unCLIP with that caption as the
text condition. The released pair is (decoded image, $\bc_k^T$): the retrieved caption
conditions the decoder and is published with the image, but the downstream projection head
is trained on $\bc_k^T$ directly.

\section{Experiments}
\subsection{Experimental Setup}
\label{sec:setup}

\paragraph{Datasets and budgets.}
We use the benchmarks adopted by prior MDD
work~\citep{wu2024vision,xu2024low,choi2026multimodal}:
Flickr30K~\citep{plummer2015flickr30k} and MS-COCO~\citep{lin2014microsoft}
with the Karpathy splits~\citep{karpathy2015deep}, distilled from the training split and
evaluated on the real test split, at budgets $K\in\{100,300,500,1000\}$. A fixed $K$ is not a
fixed compression ratio --- $K\!=\!1000$ retains $3.45\%$ of Flickr30K against $0.88\%$ of
MS-COCO --- and in CM$^2$ it is not a sampling parameter but the number of modes the
optimization is defined over.

\vspace{-10pt}
\paragraph{Evaluation protocol.}
Following prior work ~\citep{wu2024vision,xu2024low,choi2026multimodal}, quality is measured by
bidirectional retrieval on the real test split after training a downstream model on the
distilled set: Recall@$\{1,5,10\}$ in both directions, denoted IR@$k$ and TR@$k$, and their
mean. The \emph{same} distilled set is evaluated with two frozen image backbones never
involved in distillation, NF-ResNet50 and ViT-T/16, and every number is a
mean over five independently initialized runs. Both backbones are ImageNet-pretrained and have never been trained with text, the text
encoder is the frozen CLIP text encoder, and only a projection head on the text side is
trained, so all image--text alignment is learned from the $K$ distilled pairs. This is the
cross-architecture protocol of~\citet{choi2026multimodal}, and every method in
Table~\ref{tab:broad}, including TESLA-VL and LoRS, is measured under it, so its rows are
directly comparable. These scores differ from the ones trajectory-matching methods report
under the \emph{same-architecture} protocol, in which a synthetic set is evaluated on the
network it was distilled with~\citep{wu2024vision,xu2024low}.

Two aspects of this protocol, shared by every method compared here, affect how the numbers should be read. The evaluation loop of \citet{choi2026multimodal} selects its checkpoint on the
test split; we reuse it unmodified for comparability and repeat the anchoring comparison under a
validation-selected protocol, under which its sign is unchanged. The reported
dispersion covers downstream initialization alone, while mode-bank initialization and
decoder sampling each contribute more, so differences of about one recall point are not
resolvable from the printed interval; where such a difference is claimed it is a paired
change at a fixed decoder seed, reproduced with both stages resampled
(Appendix~\ref{app:protocol}).

\vspace{-10pt}
\paragraph{Implementation details.}
We use a frozen CLIP ViT-L/14~\citep{radford2021learning} as $f_\phi^I$ and $f_\phi^T$,
giving $d\!=\!768$; embeddings are extracted once and cached, so the encoders are evaluated
a single time over the corpus. The two mode matrices are optimized with AdamW for
$T\!=\!1000$ full-batch iterations, and images are synthesized with a frozen unCLIP
decoder~\citep{ramesh2022hierarchical} at $224\!\times\!224$. Distillation requires no
gradient through either the encoders or the decoder. Appendix~\ref{app:hparams} lists every
remaining hyperparameter.

\subsection{Comparison with State-of-the-Art}
\label{sec:sota}
Table~\ref{tab:broad} compares CM$^2$ with prior MDD methods under the cross-architecture
protocol of~\citet{choi2026multimodal}; Appendix~\ref{app:breakdown} gives the per-metric
breakdown against PDS~\citep{choi2026multimodal}, the strongest generative baseline under
that protocol.
On Flickr30K, CM$^2$ is ahead at every budget and on both backbones; at $K=300$ with
NF-ResNet50 it reaches $40.14$ mean recall against $29.93$ for TESLA-VL and $26.32$ for
LoRS. Over the eight settings of each dataset in Appendix~\ref{app:breakdown}, the margin
over PDS averages $+2.60$ on Flickr30K and $+1.61$ on MS-COCO and is positive in all
sixteen. The smaller MS-COCO margin tracks the compression ratio, four times tighter at a
fixed $K$, under which absolute recall is also lower for every method.
Following~\citet{choi2026multimodal} we exclude MTT-VL~\citep{wu2024vision}, whose memory
requirement at these budgets exceeds that of TESLA-VL and LoRS without a corresponding
gain.

\begin{table}[!tb]
\centering
\caption{Component ablation at $K\!=\!500$. Each intermediate row removes or
replaces exactly one component of the full method; \textsc{swap only} replaces the post-hoc
matching of \citet{choi2026multimodal} with the swapped-prediction objective of
Eq.~\eqref{eq:swap}. \vspace{2pt}}
\label{tab:ablation}
\resizebox{0.92\linewidth}{!}{%
\begin{tabular}{lcccc}
\toprule
& \multicolumn{2}{c}{Flickr30K} & \multicolumn{2}{c}{MS-COCO} \\
\cmidrule(lr){2-3}\cmidrule(lr){4-5}
Objective & NF-RN50 & ViT-T & NF-RN50 & ViT-T \\
\midrule
PDS: $k$-means + Hungarian~\citep{choi2026multimodal} & 40.91 & 28.00 & 19.75 & 13.79 \\
 Learned modes + Hungarian (no swapped prediction) &  42.28 &  28.53 &  19.36 &  13.69 \\
Swap only ($\lambda_{\mathrm{mode}}\!=\!0$) & 41.71 & 28.80 & 18.88 & 13.56 \\
 Swap + $\mathcal{L}_{\mathrm{CM}}$, positives only &  42.10 &  28.28 &  18.94 &  13.57 \\
 Swap + $\mathcal{L}_{\mathrm{CM}}$, post-hoc agreement-cell means &  42.21 &  29.09 &  20.23 &  14.29 \\
 Swap + $\mathcal{L}_{\mathrm{CM}}$, direct mode decoding, no ${}\mathcal{L}_{\mathrm{anc}}$ &  41.23 &  27.67 &  20.33 &  13.39 \\
\midrule
\textbf{ Full CM$^2$}: Swap  + $\mathcal{L}_{\mathrm{CM}}$ ${}+\mathcal{L}_{\mathrm{anc}}$, modes decoded directly &  \textbf{44.61} &  \textbf{29.41} &  \textbf{22.80} &  \textbf{14.88} \\
\bottomrule
\end{tabular}}
\vspace{-5pt}
\end{table}

\subsection{Ablation}
\label{sec:ablation}

Table~\ref{tab:ablation} isolates each term at $K\!=\!500$, starting from the PDS pipeline
of $k$-means and Hungarian matching. The full objective is best in all four settings,
improving over PDS by $+3.70$, $+1.41$, $+3.05$ and $+1.09$ recall. Replacing $k$-means with
a learned bank while keeping the post-hoc assignment leaves the method well short of the
full objective, so the gain is not a property of the clustering procedure; removing the
negatives of $\mathcal{L}_{\mathrm{CM}}$ scores below the agreement-cell rung, which keeps them, in
all four settings. Swapped prediction
fixes which index a concept occupies, and $\mathcal{L}_{\mathrm{CM}}$ aligns same-index
modes while keeping the rest apart. With NF-ResNet50,
every rung without $\mathcal{L}_{\mathrm{anc}}$ trails the full method by at least $2.3$ recall on either dataset;
with ViT-T/16 the rungs are closer, the nearest trailing by $0.32$ on Flickr30K and $0.59$ on MS-COCO.

 \paragraph{What anchoring changes.}
The effect of $\mathcal{L}_{\mathrm{anc}}$ is measurable on the mode banks before any
downstream training. Table~\ref{tab:anchor} compares three constructions on Flickr30K at
$K\!=\!100$. The agreement-cell means of the post-hoc construction
(Appendix~\ref{app:posthoc}) lie close to the real embeddings, but they are mutually
redundant and each image mode is only weakly specific to its own text mode. Learned modes
without anchoring show the opposite behavior: they are distinct and strongly paired, but
lie far from the real embeddings on which the decoder was trained. Anchoring attains
intermediate values of all three properties and yields the highest recall on both
evaluation backbones.

Anchoring also requires the bank to be initialized at the scale of the real embeddings, with
a learning rate scaled to match. This parameterization does not explain the gain on its own:
without $\mathcal{L}_{\mathrm{anc}}$, the image modes grow to roughly three times the norm
of the real embeddings and the distilled set becomes unusable (Table~\ref{tab:optctl}).

\subsection{Analysis}
\label{sec:analysis}

\paragraph{Cross-modal index agreement.}
CM$^2$ is built so that index $k$ denotes the same concept in both modalities, which can be
measured on the distilled set without any downstream training. We assign every training pair
to its nearest image mode and, independently, to its nearest text mode; the \emph{agreement
rate} is the fraction of pairs whose two indices coincide. CM$^2$ raises this rate over
post-hoc matching in all eight dataset--budget settings, by $30$--$85\%$ relative, and
leaves fewer budget slots empty in every setting (at most $1.1\%$, against up to $7.6\%$).
Tables~\ref{tab:agreement} and~\ref{tab:agreement_coco} give the full results.

The difference is also visible in the distilled pairs. We score each synthesized image
against its caption with an independent CLIP ViT-B/32 and count a pair as mismatched when
the cosine falls below $0.25$. On Flickr30K, the mismatch rate of post-hoc matching grows
with the budget, from $1.0\%$ at $K\!=\!100$ to $7.2\%$ at $K\!=\!1000$, as more
correspondences must be recovered after clustering, whereas that of CM$^2$ never exceeds
$1.0\%$ and is $0.1\%$ at $K\!=\!1000$. The two methods differ mainly in their weakest
pairs; under post-hoc matching, for example, an image of a man seated in a restaurant is
assigned a caption describing a woman organizing lettuce in a market.
Appendix~\ref{app:agreement} shows the score distributions and ranked examples
(Fig.~\ref{fig:qualitative}).

 \paragraph{Cost.} Making correspondence part of the optimization is also cheaper than recovering it afterwards. Encoding, decoding and downstream training are
identical for both methods; only mode mining differs, and there CM$^2$ replaces two
clusterings and an $O(K^3)$ assignment with a single optimization over $2Kd$ parameters. On
Flickr30K it takes $13$\,s against $172$\,s at $K\!=\!100$ and $79$\,s against $1667$\,s at
$K\!=\!1000$, a margin that widens with the budget as the accounting predicts. Both are
dominated by decoding, at ${\approx}4.8$\,s per released pair, so mode learning is under two
per cent of the pipeline. Appendix~\ref{app:cost} gives the accounting and the full
measurements.

\subsection{Transfer to Another Encoder and Generator}
\label{sec:transfer}

The preceding experiments use CLIP ViT-L/14 as the encoder and unCLIP as the generator. We
examine whether the advantage of CM$^2$ depends on this pair by replacing both components.
Modes are learned in the embedding space of OpenCLIP
ViT-H/14~\citep{cherti2023reproducible} and rendered by Stable
Diffusion~\citep{rombach2022high} through IP-Adapter~\citep{ye2023ip}, which conditions
generation on an image embedding. The objective is unmodified, $\lambda_{\mathrm{anc}}$ and
$\tau_m$ are fixed at the values of Appendix~\ref{app:hparams}, and PDS is evaluated with
the same encoder and generator.

Table~\ref{tab:transfer} reports mean recall on Flickr30K at $K\!=\!100$. The margin over
PDS is $+7.04$ with NF-ResNet50 and $+3.77$ with ViT-T/16; the advantage therefore persists
under a change of both the space in which the modes are learned and the generator that
renders them.
 


\vspace{-5pt}
\begin{table}[!tb]
\centering
\caption{Transfer to another encoder and generator. Flickr30K, $K\!=\!100$,
mean recall; each row re-runs the full pipeline with $\lambda_{\mathrm{anc}}$ and $\tau_m$
fixed at the values of Appendix~\ref{app:hparams}. Modes are learned in OpenCLIP ViT-H/14
and rendered by Stable Diffusion through IP-Adapter~\citep{ye2023ip}.
\vspace{2pt}}
\label{tab:transfer}
\vspace{2pt}

\resizebox{0.92\linewidth}{!}{%
\begin{tabular}{llcccc}
\toprule
& & \multicolumn{2}{c}{NF-ResNet50} & \multicolumn{2}{c}{ViT-T/16}\\
\cmidrule(lr){3-4}\cmidrule(lr){5-6}
Encoder + generator & Method & Mean recall & $\Delta$ & Mean recall & $\Delta$ \\
\midrule
\multirow{2}{*}{OpenCLIP ViT-H/14 + SD1.5 + IP-Adapter} & PDS~\citep{choi2026multimodal} & 25.30 & -- & 17.16 & -- \\
& CM$^2$ (ours) & \textbf{32.35} & $+7.04$ & \textbf{20.93} & $+3.77$ \\
\bottomrule
\end{tabular}}
\vspace{-10pt}
\end{table}

\section{Conclusion}
\label{sec:conclusion}

We presented CM$^2$, which learns paired image and text modes by differentiable
optimization in a frozen vision--language embedding space. Correspondence is established
during mode learning rather than recovered afterwards, and mode anchoring places each mode
where the generator can render it, so the optimized parameters are the distilled set. CM$^2$
improves mean recall over the strongest generative MDD baseline in all $16$ evaluated
settings, and the advantage persists under a substituted encoder and generator.

\bibliography{main}
\bibliographystyle{iclr2027_conference}

\appendix

\section{The post-hoc construction we replace}
\label{app:posthoc}

Prior generative pipelines, and the
ablation rungs of Sec.~\ref{sec:ablation}, close the gap between unit-norm modes and the
decoder's input distribution with a non-parametric pass applied after optimization. Each
sample is hard-assigned to its nearest mode in both modalities, and the samples on which
the two modalities agree form the agreement cell
\begin{equation}\label{eq:cell}
\resizebox{0.75\linewidth}{!}{$
\Omega_k=\left\{i\in\mathcal{D}_\rho\ :\ \arg\max_{l}\,(\bc_l^I)^\top\bz_i^I=k\ \ \wedge\ \ \arg\max_{l}\,(\bc_l^T)^\top\bz_i^T=k\right\},
$}
\end{equation}
after which each mode is replaced by the mean raw embedding of its cell,
\begin{equation}\label{eq:refine}
\hat{c}_k^{m}=
\begin{cases}
\frac{1}{|\Omega_k|}\sum_{i\in\Omega_k}\mathbf{e}_i^{m}, & \Omega_k\neq\emptyset,\\[2pt]
c_k^{m}, & \text{otherwise,}
\end{cases}
\qquad m\in\{I,T\}.
\end{equation}
$\Omega_k$ is well defined only because index $k$ denotes the same concept in both
modalities. With Eq.~\eqref{eq:anchor} in place this pass is unnecessary, and we retain
Eq.~\eqref{eq:cell} solely as a diagnostic of index agreement (Table~\ref{tab:agreement})
and Eq.~\eqref{eq:refine} as the construction against which anchoring is compared
(Tables~\ref{tab:ablation} and~\ref{tab:anchor}). An empty cell has no agreeing sample and
falls back to an uninformative center, which is one reason the pass is undesirable: at
$K\!=\!1000$ it affects $7.6\%$ of the budget.

\section{Hyperparameters}
\label{app:hparams}

The mode banks are optimized with AdamW, without weight decay, for $T\!=\!1000$ full-batch
iterations. Both banks start from one shared random initialization, rescaled to the mean
norm of the real embeddings of each modality, and the base learning rate of $10^{-2}$ is
multiplied by the mean image-embedding norm to match. Rows are not renormalized; the swap
and mode-level terms act on their unit-normalized views (Sec.~\ref{sec:method}). The prediction
temperature is $\tau_p\!=\!0.1$, the Sinkhorn regularizer $\epsilon\!=\!0.05$ with three
normalization iterations, the mode-level temperature $\tau_m\!=\!0.1$, the alignment weight
$\lambda_{\mathrm{mode}}\!=\!1.0$ with warm-up $T_{\mathrm{warm}}\!=\!10$, and
$\lambda_{\mathrm{anc}}\!=\!1.0$. Synthesis uses $100$ denoising steps, classifier-free
guidance scale $5$ and noise level $10$. No hyperparameter is tuned per dataset or per budget.

\section{Evaluation protocol and sources of variance}
\label{app:protocol}

\paragraph{Checkpoint selection.} The evaluation loop we inherit
from~\citet{choi2026multimodal} trains a downstream model on the distilled set, scores a
fixed schedule of checkpoints, and reports the best of them; in the released implementation
that score is computed on the test split, so selection and reporting draw on the same data.
We reuse the loop unmodified, because changing it would make our numbers incomparable with
the published ones, and we repeat the comparisons under a protocol that instead selects on
the validation split and evaluates the selected checkpoint once on test.
The conclusions do not depend on the choice: at $K\!\in\!\{100,500\}$, the eight paired
cells for which both protocols were run, the effect of $\mathcal{L}_{\mathrm{anc}}$ is
positive in all eight under validation selection, with mean $+2.18$ on NF-ResNet50 and
$+1.20$ on ViT-T/16, against $+2.23$ and $+1.12$ on the same cells under the inherited
loop.

\paragraph{Which stages carry the variance.} The intervals printed in
Tables~\ref{tab:flickr} and~\ref{tab:coco} are standard deviations over
five downstream initializations, the last of three stochastic stages. The two earlier ones
are larger: resampling the decoder seed alone moves mean recall by up to $1.16$, and
resampling the mode-bank seed by roughly $0.5$, both exceeding the downstream standard
deviation. A difference of about one recall point between two rows of the same table is
therefore not resolvable from the printed interval. Where we claim such a difference we
report it as a paired change at a fixed decoder seed, and verify it in a repeat that
resamples the mode-bank seed and the decoder seed together; those repeats are the right-hand
block of Table~\ref{tab:anchor_grid}, in which the effect remains positive in eight of
eight configurations with mean $+1.40$.

\section{Per-metric retrieval results}
\label{app:breakdown}

Table~\ref{tab:broad} reports mean recall, which is the quantity compared throughout the
body. Tables~\ref{tab:flickr} and~\ref{tab:coco} give the underlying per-metric breakdown against
PDS~\citep{choi2026multimodal}, the strongest generative baseline under this protocol, at
every budget and for both evaluation backbones. Every entry is the mean over five
independently initialized downstream runs.

\begin{table}[!tb]
\centering
\caption{Image--text retrieval on Flickr30K. All methods distill the same training split into $K$ pairs; the same distilled set is then evaluated with two frozen backbones. Best per column within each budget in \textbf{bold}. PDS rows at $K\!\in\!\{100,300\}$ are the published results of \citet{choi2026multimodal},
which report no standard deviation; all other entries are means $\pm$ standard deviation
over five downstream runs.}
\label{tab:flickr}
\resizebox{\linewidth}{!}{%
\begin{tabular}{llcccccc | c}
\toprule
& & \multicolumn{3}{c}{Text-to-Image} & \multicolumn{3}{c}{Image-to-Text} & \\
\cmidrule(lr){3-5}\cmidrule(lr){6-8}
Method & $K$ & IR@1 & IR@5 & IR@10 & TR@1 & TR@5 & TR@10 & Mean \\
\midrule
\multicolumn{9}{l}{\emph{Evaluation backbone: NF-ResNet50}} \\
PDS~\citep{choi2026multimodal} & 100 & 7.90 & 25.80 & 37.30 & 10.20 & 28.20 & 39.00 & 24.73 \\  

CM$^2$ (ours) & 100 & \textbf{11.01}{\scriptsize$\pm$0.32} & \textbf{31.91}{\scriptsize$\pm$0.16} & \textbf{43.85}{\scriptsize$\pm$0.17} & \textbf{14.32}{\scriptsize$\pm$0.48} & \textbf{33.50}{\scriptsize$\pm$0.40} & \textbf{45.26}{\scriptsize$\pm$0.94} & \textbf{29.97}{\scriptsize$\pm$0.26} \\  
\cmidrule(lr){1-9}
PDS~\citep{choi2026multimodal} & 300 & 14.40 & 38.10 & 51.40 & 18.70 & 45.00 & 57.80 & 37.57 \\  
CM$^2$ (ours) & 300 & \textbf{16.79}{\scriptsize$\pm$0.22} & \textbf{41.82}{\scriptsize$\pm$0.31} & \textbf{55.16}{\scriptsize$\pm$0.18} & \textbf{21.62}{\scriptsize$\pm$0.64} & \textbf{46.74}{\scriptsize$\pm$0.14} & \textbf{58.72}{\scriptsize$\pm$0.60} & \textbf{40.14}{\scriptsize$\pm$0.18} \\  
\cmidrule(lr){1-9}
PDS~\citep{choi2026multimodal} & 500 & 16.54{\scriptsize$\pm$0.09} & 42.13{\scriptsize$\pm$0.24} & 55.06{\scriptsize$\pm$0.29} & 22.52{\scriptsize$\pm$0.52} & 48.36{\scriptsize$\pm$0.39} & 60.84{\scriptsize$\pm$0.50} & 40.91{\scriptsize$\pm$0.13} \\  
CM$^2$ (ours) & 500 & \textbf{19.66}{\scriptsize$\pm$0.32} & \textbf{46.16}{\scriptsize$\pm$0.37} & \textbf{58.36}{\scriptsize$\pm$0.13} & \textbf{25.60}{\scriptsize$\pm$0.76} & \textbf{52.98}{\scriptsize$\pm$0.64} & \textbf{64.92}{\scriptsize$\pm$0.41} & \textbf{44.61}{\scriptsize$\pm$0.15} \\  
\cmidrule(lr){1-9}
PDS~\citep{choi2026multimodal} & 1000 & 18.40{\scriptsize$\pm$0.23} & 44.23{\scriptsize$\pm$0.24} & 57.93{\scriptsize$\pm$0.37} & 25.72{\scriptsize$\pm$0.71} & 54.04{\scriptsize$\pm$0.56} & 66.48{\scriptsize$\pm$0.28} & 44.47{\scriptsize$\pm$0.17} \\  
CM$^2$ (ours) & 1000 & \textbf{21.60}{\scriptsize$\pm$0.36} & \textbf{48.57}{\scriptsize$\pm$0.56} & \textbf{61.38}{\scriptsize$\pm$0.37} & \textbf{29.70}{\scriptsize$\pm$1.06} & \textbf{58.80}{\scriptsize$\pm$0.32} & \textbf{70.86}{\scriptsize$\pm$0.79} & \textbf{48.48}{\scriptsize$\pm$0.16} \\  
\midrule
\multicolumn{9}{l}{\emph{Evaluation backbone: ViT-T/16}} \\
PDS~\citep{choi2026multimodal} & 100 & 6.80 & 19.20 & 28.50 & \textbf{6.60} & 17.50 & \textbf{26.90} & 17.58 \\  
CM$^2$ (ours) & 100 & \textbf{7.98}{\scriptsize$\pm$0.20} & \textbf{22.65}{\scriptsize$\pm$0.22} & \textbf{32.23}{\scriptsize$\pm$0.19} & 6.42{\scriptsize$\pm$0.32} & \textbf{18.40}{\scriptsize$\pm$0.43} & 26.76{\scriptsize$\pm$0.65} & \textbf{19.07}{\scriptsize$\pm$0.14} \\  
\cmidrule(lr){1-9}
PDS~\citep{choi2026multimodal} & 300 & 9.10 & 27.30 & 38.50 & 9.60 & 26.10 & 37.50 & 24.68 \\  
CM$^2$ (ours) & 300 & \textbf{10.94}{\scriptsize$\pm$0.25} & \textbf{29.43}{\scriptsize$\pm$0.27} & \textbf{40.86}{\scriptsize$\pm$0.34} & \textbf{11.20}{\scriptsize$\pm$0.30} & \textbf{28.36}{\scriptsize$\pm$0.71} & \textbf{38.44}{\scriptsize$\pm$0.77} & \textbf{26.54}{\scriptsize$\pm$0.22} \\  
\cmidrule(lr){1-9}
PDS~\citep{choi2026multimodal} & 500 & 11.82{\scriptsize$\pm$0.18} & 29.94{\scriptsize$\pm$0.26} & 41.00{\scriptsize$\pm$0.45} & 12.44{\scriptsize$\pm$0.63} & \textbf{31.30}{\scriptsize$\pm$0.59} & 41.52{\scriptsize$\pm$0.46} & 28.00{\scriptsize$\pm$0.30} \\  
CM$^2$ (ours) & 500 & \textbf{12.98}{\scriptsize$\pm$0.26} & \textbf{33.44}{\scriptsize$\pm$0.35} & \textbf{44.61}{\scriptsize$\pm$0.55} & \textbf{12.98}{\scriptsize$\pm$0.12} & 30.72{\scriptsize$\pm$0.80} & \textbf{41.74}{\scriptsize$\pm$0.72} & \textbf{29.41}{\scriptsize$\pm$0.20} \\  
\cmidrule(lr){1-9}
PDS~\citep{choi2026multimodal} & 1000 & 13.30{\scriptsize$\pm$0.40} & 34.40{\scriptsize$\pm$0.53} & 45.67{\scriptsize$\pm$0.62} & 13.94{\scriptsize$\pm$0.33} & 34.72{\scriptsize$\pm$0.59} & \textbf{46.40}{\scriptsize$\pm$0.64} & 31.41{\scriptsize$\pm$0.25} \\  
CM$^2$ (ours) & 1000 & \textbf{14.29}{\scriptsize$\pm$0.17} & \textbf{35.00}{\scriptsize$\pm$0.21} & \textbf{46.20}{\scriptsize$\pm$0.26} & \textbf{14.90}{\scriptsize$\pm$0.45} & \textbf{34.80}{\scriptsize$\pm$0.50} & 46.36{\scriptsize$\pm$1.32} & \textbf{31.92}{\scriptsize$\pm$0.42} \\  
\bottomrule
\end{tabular}}
\vspace{-5pt}
\end{table}

\begin{table}[!tb]
\centering
\caption{Image--text retrieval on MS-COCO. All methods distill the same training split into $K$ pairs; the same distilled set is then evaluated with two frozen backbones. Best per column within each budget in \textbf{bold}. PDS rows at $K\!\in\!\{100,300\}$ are the published results of \citet{choi2026multimodal},
which report no standard deviation; all other entries are means $\pm$ standard deviation
over five downstream runs. }
\label{tab:coco}
\resizebox{\linewidth}{!}{%
\begin{tabular}{llcccccc | c}
\toprule
& & \multicolumn{3}{c}{Text-to-Image} & \multicolumn{3}{c}{Image-to-Text} & \\
\cmidrule(lr){3-5}\cmidrule(lr){6-8}
Method & $K$ & IR@1 & IR@5 & IR@10 & TR@1 & TR@5 & TR@10 & Mean \\
\midrule
\multicolumn{9}{l}{\emph{Evaluation backbone: NF-ResNet50}} \\
PDS~\citep{choi2026multimodal} & 100 & 2.80 & 10.00 & 17.30 & 4.50 & 14.00 & 21.40 & 11.67 \\  
CM$^2$ (ours) & 100 & \textbf{3.13}{\scriptsize$\pm$0.03} & \textbf{11.97}{\scriptsize$\pm$0.04} & \textbf{20.09}{\scriptsize$\pm$0.08} & \textbf{4.58}{\scriptsize$\pm$0.13} & \textbf{14.15}{\scriptsize$\pm$0.38} & \textbf{22.10}{\scriptsize$\pm$0.30} & \textbf{12.67}{\scriptsize$\pm$0.13} \\  
\cmidrule(lr){1-9}
PDS~\citep{choi2026multimodal} & 300 & 5.30 & 17.20 & 27.20 & 7.40 & 20.70 & 30.20 & 18.00 \\  
CM$^2$ (ours) & 300 & \textbf{6.29}{\scriptsize$\pm$0.09} & \textbf{19.59}{\scriptsize$\pm$0.09} & \textbf{30.01}{\scriptsize$\pm$0.15} & \textbf{8.19}{\scriptsize$\pm$0.24} & \textbf{22.73}{\scriptsize$\pm$0.48} & \textbf{33.17}{\scriptsize$\pm$0.33} & \textbf{20.00}{\scriptsize$\pm$0.17} \\  
\cmidrule(lr){1-9}
PDS~\citep{choi2026multimodal} & 500 & 6.36{\scriptsize$\pm$0.09} & 19.43{\scriptsize$\pm$0.09} & 29.34{\scriptsize$\pm$0.10} & 8.07{\scriptsize$\pm$0.13} & 22.58{\scriptsize$\pm$0.19} & 32.74{\scriptsize$\pm$0.18} & 19.75{\scriptsize$\pm$0.06} \\  
CM$^2$ (ours) & 500 & \textbf{7.46}{\scriptsize$\pm$0.13} & \textbf{22.30}{\scriptsize$\pm$0.17} & \textbf{33.49}{\scriptsize$\pm$0.20} & \textbf{9.72}{\scriptsize$\pm$0.27} & \textbf{26.40}{\scriptsize$\pm$0.44} & \textbf{37.41}{\scriptsize$\pm$0.29} & \textbf{22.80}{\scriptsize$\pm$0.13} \\  
\cmidrule(lr){1-9}
PDS~\citep{choi2026multimodal} & 1000 & 7.42{\scriptsize$\pm$0.03} & 21.75{\scriptsize$\pm$0.16} & 32.66{\scriptsize$\pm$0.16} & 9.80{\scriptsize$\pm$0.25} & 26.45{\scriptsize$\pm$0.45} & 37.60{\scriptsize$\pm$0.29} & 22.61{\scriptsize$\pm$0.22} \\  
CM$^2$ (ours) & 1000 & \textbf{8.68}{\scriptsize$\pm$0.11} & \textbf{24.59}{\scriptsize$\pm$0.16} & \textbf{35.92}{\scriptsize$\pm$0.13} & \textbf{12.16}{\scriptsize$\pm$0.23} & \textbf{29.89}{\scriptsize$\pm$0.26} & \textbf{41.65}{\scriptsize$\pm$0.49} & \textbf{25.48}{\scriptsize$\pm$0.14} \\  
\midrule
\multicolumn{9}{l}{\emph{Evaluation backbone: ViT-T/16}} \\
PDS~\citep{choi2026multimodal} & 100 & 2.30 & 8.60 & 14.50 & 2.20 & 7.70 & 13.20 & 8.08 \\  
CM$^2$ (ours) & 100 & \textbf{2.78}{\scriptsize$\pm$0.03} & \textbf{10.07}{\scriptsize$\pm$0.15} & \textbf{16.93}{\scriptsize$\pm$0.25} & \textbf{2.50}{\scriptsize$\pm$0.17} & \textbf{9.39}{\scriptsize$\pm$0.24} & \textbf{15.10}{\scriptsize$\pm$0.43} & \textbf{9.46}{\scriptsize$\pm$0.12} \\  
\cmidrule(lr){1-9}
PDS~\citep{choi2026multimodal} & 300 & 4.10 & 13.40 & 21.20 & 3.70 & 12.60 & 19.80 & 12.47 \\  
CM$^2$ (ours) & 300 & \textbf{4.68}{\scriptsize$\pm$0.06} & \textbf{15.51}{\scriptsize$\pm$0.11} & \textbf{23.80}{\scriptsize$\pm$0.12} & \textbf{3.78}{\scriptsize$\pm$0.16} & \textbf{12.79}{\scriptsize$\pm$0.27} & \textbf{20.35}{\scriptsize$\pm$0.11} & \textbf{13.48}{\scriptsize$\pm$0.05} \\  
\cmidrule(lr){1-9}
PDS~\citep{choi2026multimodal} & 500 & 4.59{\scriptsize$\pm$0.09} & 14.67{\scriptsize$\pm$0.29} & 22.60{\scriptsize$\pm$0.31} & 4.15{\scriptsize$\pm$0.12} & 14.42{\scriptsize$\pm$0.39} & 22.28{\scriptsize$\pm$0.29} & 13.79{\scriptsize$\pm$0.11} \\  
CM$^2$ (ours) & 500 & \textbf{5.48}{\scriptsize$\pm$0.09} & \textbf{16.77}{\scriptsize$\pm$0.17} & \textbf{25.54}{\scriptsize$\pm$0.21} & \textbf{4.54}{\scriptsize$\pm$0.15} & \textbf{14.43}{\scriptsize$\pm$0.27} & \textbf{22.51}{\scriptsize$\pm$0.53} & \textbf{14.88}{\scriptsize$\pm$0.15} \\  
\cmidrule(lr){1-9}
PDS~\citep{choi2026multimodal} & 1000 & 5.19{\scriptsize$\pm$0.02} & 16.65{\scriptsize$\pm$0.17} & 25.43{\scriptsize$\pm$0.12} & \textbf{5.24}{\scriptsize$\pm$0.09} & \textbf{17.68}{\scriptsize$\pm$0.42} & \textbf{26.54}{\scriptsize$\pm$0.40} & 16.12{\scriptsize$\pm$0.09} \\  
CM$^2$ (ours) & 1000 & \textbf{6.23}{\scriptsize$\pm$0.07} & \textbf{18.61}{\scriptsize$\pm$0.20} & \textbf{27.87}{\scriptsize$\pm$0.30} & 5.12{\scriptsize$\pm$0.27} & 16.60{\scriptsize$\pm$0.73} & 25.24{\scriptsize$\pm$0.75} & \textbf{16.61}{\scriptsize$\pm$0.30} \\  
\bottomrule
\end{tabular}}
\end{table}

\section{Intrinsic diagnostics of the distilled set}
\label{app:agreement}

\begin{figure}[t]
\centering
\includegraphics[width=0.99\linewidth]{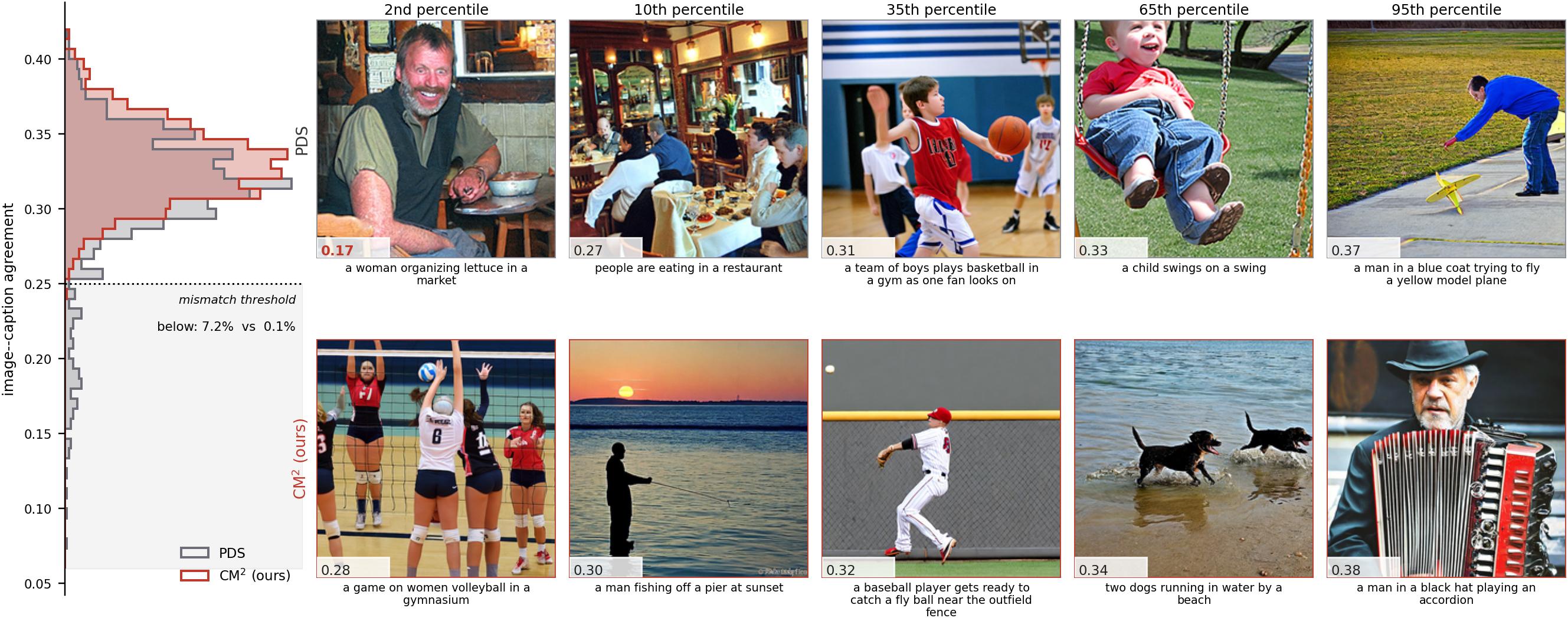}
\caption{Distilled image--caption pairs on Flickr30K at $K\!=\!1000$.
\emph{Left:} distribution over the $K$ distilled pairs of the CLIP ViT-B/32 cosine
between each synthesized image and the caption it is paired with; the scoring backbone is
independent of the ViT-L/14 in which the modes are learned. CM$^2$ scores slightly higher in
the bulk, and the two methods separate in the lower tail, where $7.2\%$ of the pairs obtained by post-hoc
matching fall below the mismatch threshold against $0.1\%$ for CM$^2$.
\emph{Right:} for each method, the pair lying at a fixed set of percentiles of \emph{its
own} score distribution, annotated with that score; the comparison is therefore matched
in rank rather than selected by hand. The two methods are close above the
median, and differ most in what their weakest pairs look like: at the $2$nd percentile,
post-hoc matching pairs a man seated in a restaurant with a caption describing a woman
organizing lettuce in a market.}
\label{fig:qualitative}
\end{figure}

Table~\ref{tab:agreement} reports the diagnostics of Sec.~\ref{sec:analysis} on Flickr30K
and Table~\ref{tab:agreement_coco} on MS-COCO; Fig.~\ref{fig:qualitative} shows the
image--caption score distributions from which the mismatch rates are computed, together with
pairs drawn at matched percentiles of each method's own distribution.

\begin{table}[!tb]
\centering
\caption{Intrinsic properties of the distilled set, Flickr30K. \emph{Agreement}: fraction of
training pairs whose nearest image mode and nearest text mode carry the same index, i.e.\
the population of $\Omega_k$ in Eq.~\eqref{eq:cell}, measured on the learned bank $(C^I,C^T)$ for CM$^2$ and on the matched prototypes for PDS. \emph{Slot coverage}: fraction of the
$K$ budget slots with a non-empty agreement set. \emph{Mismatched pairs}: fraction of
distilled pairs whose image and caption score below a CLIP ViT-B/32 cosine of $0.25$,
measured with a backbone independent of the ViT-L/14 the modes are built in. All three are
measured on the distilled set, not on the retrieval task. The MS-COCO counterpart is Table~\ref{tab:agreement_coco}.}
\label{tab:agreement}
\resizebox{0.7\linewidth}{!}{%
\begin{tabular}{lllcccc}
\toprule
& & & \multicolumn{4}{c}{Budget $K$} \\
\cmidrule(lr){4-7}
Dataset & Metric & Method & 100 & 300 & 500 & 1000 \\
\midrule
\multirow{6}{*}{Flickr30K}
 & \multirow{2}{*}{Agreement $\uparrow$} & PDS & 0.331 & 0.311 & 0.295 & 0.273 \\
 & & CM$^2$ & \textbf{0.601} & \textbf{0.547} & \textbf{0.527} & \textbf{0.506} \\
\cmidrule(lr){2-7}
 & \multirow{2}{*}{Slot coverage $\uparrow$} & PDS & 0.990 & 0.973 & 0.956 & 0.924 \\
 & & CM$^2$ & \textbf{1.000} & \textbf{1.000} & \textbf{1.000} & \textbf{1.000} \\
\cmidrule(lr){2-7}
 & \multirow{2}{*}{Mismatched pairs $\downarrow$} & PDS & 1.0\% & 1.3\% & 3.8\% & 7.2\% \\
 & & CM$^2$ & 1.0\% & \textbf{0.3\%} & \textbf{0.4\%} & \textbf{0.1\%} \\

\bottomrule
\end{tabular}}
\end{table}

\begin{table}[!tb]
\centering
\caption{Intrinsic properties of the distilled set, MS-COCO. Columns and metrics are
those of Table~\ref{tab:agreement}.}
\label{tab:agreement_coco}
\resizebox{0.7\linewidth}{!}{%
\begin{tabular}{lllcccc}
\toprule
& & & \multicolumn{4}{c}{Budget $K$} \\
\cmidrule(lr){4-7}
Dataset & Metric & Method & 100 & 300 & 500 & 1000 \\
\midrule
\multirow{6}{*}{MS-COCO}
 & \multirow{2}{*}{Agreement $\uparrow$} & PDS & 0.568 & 0.391 & 0.332 & 0.278 \\
 & & CM$^2$ & \textbf{0.740} & \textbf{0.584} & \textbf{0.528} & \textbf{0.466} \\
\cmidrule(lr){2-7}
 & \multirow{2}{*}{Slot coverage $\uparrow$} & PDS & 0.970 & 0.970 & 0.956 & 0.954 \\
 & & CM$^2$ & \textbf{1.000} & \textbf{1.000} & \textbf{1.000} & \textbf{0.989} \\
\cmidrule(lr){2-7}
 & \multirow{2}{*}{Mismatched pairs $\downarrow$} & PDS & 1.0\% & 2.7\% & 4.2\% & 4.5\% \\
 & & CM$^2$ & \textbf{0.0\%} & \textbf{0.3\%} & \textbf{0.0\%} & \textbf{0.1\%} \\
\bottomrule
\end{tabular}}
\vspace{-10pt}
\end{table}

\section{Mode anchoring}
\label{app:anchor}

Table~\ref{tab:anchor} reports what anchoring changes about the geometry of the bank at a
single budget. Table~\ref{tab:anchor_grid} reports the resulting change in retrieval over
the full grid of datasets, budgets and evaluation backbones.

\begin{table}[!tb]
\centering
\caption{What mode anchoring changes about the distilled bank. Flickr30K, $K\!=\!100$. \emph{Pair margin} is an image mode's cosine to its own text mode less its mean cosine to the other text modes, and measures how specifically the two banks are paired. \emph{Between-mode} is the mean cosine between distinct image modes, so a lower value means the budget is spent on less mutually redundant samples. \emph{Nearest-real} is the mean cosine from each mode to its closest real training embedding, reported for the image and text bank respectively, and indicates whether a mode lies where the decoder was estimated. The two limiting constructions each forfeit one property; anchoring optimizes neither directly and attains an intermediate value of both. Table~\ref{tab:anchor_grid} gives the change in retrieval over the full budget grid.}
\label{tab:anchor}

\resizebox{\linewidth}{!}{%
\begin{tabular}{lccccc}
\toprule
Construction & Pair margin\,$\uparrow$ & Between-mode\,$\downarrow$ & Nearest-real\,$\uparrow$ & NF-RN50 & ViT-T \\
\midrule
Agreement-cell means (Eq.~\ref{eq:refine}) & +0.161 & 0.800 & 0.91\,/\,0.89 & 27.43 & 16.88 \\
Learned modes, no anchoring & +0.855 & -0.007 & 0.41\,/\,0.52 & 28.50 & 18.43 \\
Learned modes $+\,\mathcal{L}_{\mathrm{anc}}$ (ours) & +0.710 & 0.214 & 0.75\,/\,0.80 & \textbf{29.97} & \textbf{19.07} \\
\bottomrule
\end{tabular}
}

\vspace{-8pt}
\end{table}

\begin{table}[!tb]
\centering
\caption{Change in mean recall from $\mathcal{L}_{\mathrm{anc}}$, over the full grid. The left block fixes the decoder seed so that decoder sampling does not enter the comparison; the right block resamples the mode-bank seed and the decoder seed together, these being the two stages that contribute more variability than downstream training does. ``$-$'' marks a configuration for which the independent repeat was not run.\vspace{2pt}}
\label{tab:anchor_grid}
\vspace{2pt}

\resizebox{\linewidth}{!}{%
\begin{tabular}{llcccc}
\toprule
& & \multicolumn{2}{c}{Shared bank, paired decoder} & \multicolumn{2}{c}{Independent bank and decoder}\\
\cmidrule(lr){3-4}\cmidrule(lr){5-6}
Dataset & $K$ & NF-RN50 & ViT-T & NF-RN50 & ViT-T \\
\midrule
Flickr30K & 100 & +2.54 & +2.19 & +1.79 & +2.13 \\
Flickr30K & 300 & +0.62 & +0.25 & $-$ & $-$ \\
Flickr30K & 500 & +2.40 & +0.32 & +1.17 & +0.07 \\
Flickr30K & 1000 & +0.69 & -1.32 & $-$ & $-$ \\
MS-COCO & 100 & +1.41 & +1.37 & +1.56 & +1.10 \\
MS-COCO & 300 & +2.69 & +1.19 & $-$ & $-$ \\
MS-COCO & 500 & +2.57 & +0.59 & +2.99 & +0.39 \\
MS-COCO & 1000 & +2.68 & +0.28 & $-$ & $-$ \\
\midrule
\multicolumn{6}{l}{Positive in 15 of 16 paired comparisons (mean $+1.28$) and 8 of 8 independent repeats (mean $+1.40$).}\\
\bottomrule
\end{tabular}
}
\vspace{-6pt}
\end{table}

\subsection{Optimizer-only control}
\label{app:optctl}

Anchoring requires a bank initialized at the real embedding scale together with a learning
rate scaled to match. The control below applies that parameterization without the term, and
isolates the term from the parameterization it requires (Table~\ref{tab:optctl}).

\begin{table}[!tb]
\centering
\caption{Optimizer-only control for $\mathcal{L}_{\mathrm{anc}}$. The anchored bank is initialized at the real embedding scale and uses a learning rate scaled accordingly. Applying both without the anchoring term leaves the mode norm unconstrained: it grows to roughly three times the real scale, outside the range on which the decoder was estimated, and the resulting distilled set is unusable. The scaled parameterization therefore does not account for the improvement reported in Table~\ref{tab:anchor}; it is a requirement of the term rather than an independent cause.}
\label{tab:optctl}
\begin{tabular}{llccc}
\toprule
Dataset & $K$ & Scaled bank, no $\mathcal{L}_{\mathrm{anc}}$ & Full method & $\|C^I\|$ / real \\
\midrule
Flickr30K & 100 & 1.26 & \textbf{29.97} & 2.70 \\
Flickr30K & 500 & 1.09 & \textbf{44.61} & 2.89 \\
MS-COCO & 100 & 0.20 & \textbf{12.67} & 3.02 \\
MS-COCO & 500 & 0.22 & \textbf{22.80} & 3.02 \\
\bottomrule
\end{tabular}
\end{table}

\section{Cost of the pipeline}
\label{app:cost}

Generative distillation has four stages: encoding the corpus once with the frozen CLIP
pair, mining the modes, decoding one image per mode, and training the downstream model.
Only mode mining differs between CM$^2$ and post-hoc matching; the other three run the same
encoder, decoder, number of denoising steps and evaluation loop on a set of the same size.

\paragraph{Complexity.} Each CM$^2$ iteration forms two $N\!\times\!K$ similarity matrices
at $O(NKd)$, runs $s$ Sinkhorn--Knopp normalizations at $O(sNK)$ and evaluates
$\mathcal{L}_{\mathrm{CM}}$ at $O(K^2d)$, for $O(T(NKd+sNK+K^{2}d))$ in total and $O(NK)$
memory; no matching stage follows. Post-hoc matching runs two clusterings at $O(INKd)$ each
for $I$ passes over the corpus, one further pass for the co-occurrence table, and an
$O(K^3)$ Hungarian assignment~\citep{kuhn1955hungarian}. Both pay the $NKd$ term; the
baseline pays it once per modality and adds a term cubic in the budget.

\paragraph{Measurements.} Table~\ref{tab:cost} reports mode-mining wall-clock time on one
A100 with the released implementation of each method: CM$^2$ runs on the GPU, and the
baseline's $k$-means is the CPU implementation its authors use. CM$^2$ is faster at every
budget, by $13\times$ to $21\times$ on Flickr30K and $4.4\times$ to $5.7\times$ on MS-COCO,
where the larger $N$ weighs more on full-batch optimization than on mini-batch $k$-means.
Neither method dominates the pipeline. Decoding takes ${\approx}4.8$\,s per pair at $100$
denoising steps, about $80$ minutes at $K\!=\!1000$, against $79$\,s for CM$^2$ on
Flickr30K (under $2\%$) and $28$ minutes for post-hoc matching. Establishing correspondence
during optimization therefore adds no cost to the pipeline.

\begin{table}[!tb]
\centering
\caption{\red{Mode-mining cost, the one stage of the pipeline in which the two
methods differ, measured on one A100 with the released implementation of each. $N$ is the
number of image--text rows surviving the alignment filter. Encoding, decoding and downstream
training are identical for the two methods and are excluded.\vspace{2pt}}}
\label{tab:cost}

\resizebox{0.86\linewidth}{!}{%
\begin{tabular}{llcccc}
\toprule
& & \multicolumn{4}{c}{mode-mining time (s)} \\
\cmidrule(lr){3-6}
Dataset & Method & $K\!=\!100$ & $K\!=\!300$ & $K\!=\!500$ & $K\!=\!1000$ \\
\midrule
\multirow{2}{*}{Flickr30K ($N\!=\!116{,}000$)} & post-hoc matching~\citep{choi2026multimodal} & 172 & 498 & 839 & 1667 \\
 & CM$^2$ (ours) & \textbf{13} & \textbf{26} & \textbf{42} & \textbf{79} \\
\midrule
\multirow{2}{*}{MS-COCO ($N\!=\!453{,}398$)} & post-hoc matching~\citep{choi2026multimodal} & 170 & 499 & 835 & 1658 \\
 & CM$^2$ (ours) & \textbf{39} & \textbf{95} & \textbf{157} & \textbf{292} \\
\bottomrule
\end{tabular}}
\vspace{-10pt}
\end{table}

\end{document}